\documentclass[10pt,twocolumn,letterpaper]{article}

\usepackage[pagenumbers]{tokenbrush}

\newcommand{\TODO}[1]{\textbf{\color{red}[TODO: #1]}}

\providecommand{\parhead}[1]{\noindent\textbf{#1}}

\usepackage{microtype}

\input{tables/numbers}

\newif\ifshowoutline
\showoutlinetrue

\makeatletter
\providecommand{\skel@box}[3]{\fbox{\parbox[c][#1][c]{\dimexpr\linewidth-2\fboxsep-2\fboxrule\relax}{\centering\footnotesize\itshape #2\\[2pt]\upshape\color{black!60}[placeholder, target height #1; replaced automatically once \texttt{\detokenize{#3}} is delivered]}}}
\providecommand{\skel@fig}[5]{\IfFileExists{floats/#1.tex}{\input{floats/#1}}{\begin{figure#2}[t]\centering\skel@box{#4}{#5}{floats/#1.tex}\caption{\figcap{#1}{#5}}\label{#3}\end{figure#2}}}
\providecommand{\skel@tab}[5]{\IfFileExists{tables/#1.tex}{\input{tables/#1}}{\begin{table#2}[t]\centering\caption{\figcap{#1}{#5}}\label{#3}\skel@box{#4}{#5}{tables/#1.tex}\end{table#2}}}
\providecommand{\skel@top}[5]{\IfFileExists{floats/#1.tex}{\input{floats/#1}}{\begin{center}\skel@box{#4}{#5}{floats/#1.tex}\captionof{figure}{\figcap{#1}{#5}}\label{#3}\end{center}}}
\providecommand{\skelreg}[6]{\@namedef{skel@#1}{#2{#1}{#3}{#4}{#5}{#6}}}
\providecommand{\placefloat}[1]{\@ifundefined{skel@#1}{\TODO{unregistered float #1}}{\@nameuse{skel@#1}}}
\skelreg{teaser}{\skel@top}{}{fig:teaser}{3.0in}{One avatar in four styles}
\skelreg{overview}{\skel@fig}{*}{fig:overview}{2.86in}{Data engine and model}
\skelreg{tab_main}{\skel@tab}{*}{tab:main}{2.1in}{Comparison with existing methods}
\skelreg{fig_view}{\skel@fig}{}{fig:view}{1.11in}{Style gap by viewing angle}
\skelreg{qual}{\skel@fig}{*}{fig:qual}{6.24in}{Qualitative comparison}
\skelreg{fig_user}{\skel@fig}{}{fig:user}{1.08in}{User study}
\skelreg{tab_abl}{\skel@tab}{}{tab:abl}{1.3in}{Ablation study}
\skelreg{fig_abl}{\skel@fig}{}{fig:abl}{1.7in}{Ablation examples}
\skelreg{ctrl}{\skel@fig}{}{fig:ctrl}{1.04in}{Style control}
\skelreg{wild}{\skel@fig}{}{fig:wild}{0.9in}{Single-image input}
\skelreg{supp_fig_data}{\skel@fig}{*}{fig:supp_data}{4.48in}{Paired samples from the data engine}
\skelreg{supp_qual_more}{\skel@fig}{*}{fig:supp_qual_more}{6.43in}{More qualitative comparisons}
\skelreg{supp_qual_further}{\skel@fig}{*}{fig:supp_qual_further}{7.03in}{Qualitative comparison with the front anchor given to the baselines}
\skelreg{supp_tab_main}{\skel@tab}{*}{tab:supp_main}{3.8in}{Comparison with existing methods, all metrics}
\skelreg{supp_tab_view}{\skel@tab}{*}{tab:supp_view}{2.6in}{Comparison by viewing angle}
\skelreg{supp_tab_seen}{\skel@tab}{*}{tab:supp_seen}{2.6in}{Seen and unseen people}
\skelreg{supp_ctrl}{\skel@fig}{*}{fig:supp_ctrl}{4.03in}{More control results}
\skelreg{supp_study_ui}{\skel@fig}{*}{fig:supp_study_ui}{4.30in}{User study interface}
\skelreg{supp_tab_geom}{\skel@tab}{}{tab:supp_geom}{1.2in}{Changes of the Gaussian attributes}
\skelreg{supp_fig_geom}{\skel@fig}{*}{fig:supp_geom}{3.4in}{Surface normals}
\skelreg{supp_fig_pose}{\skel@fig}{}{fig:supp_pose}{2.42in}{Other poses}
\skelreg{supp_tab_dge}{\skel@tab}{}{tab:supp_dge}{1.55in}{Comparison with a 3D editing method}
\skelreg{supp_fig_dge}{\skel@fig}{*}{fig:supp_dge}{2.39in}{Qualitative comparison with DGE}
\skelreg{supp_fig_capture}{\skel@fig}{}{fig:supp_capture}{1.52in}{In-the-wild input}
\makeatother

\ifdefined\pdfsuppressptexinfo \pdfsuppressptexinfo=-1 \fi

\newif\ifappendsupp
\appendsupptrue

\definecolor{linkblue}{rgb}{0.21,0.49,0.74}
\usepackage[pagebackref,breaklinks,colorlinks,allcolors=linkblue]{hyperref}

\title{TokenBrush: Feed-Forward Gaussian Avatar Stylization via Token Modulation}

\providecommand{\projectpage}{\newline\mbox{\small\href{https://visionary-laboratory.github.io/TokenBrush}{\nolinkurl{visionary-laboratory.github.io/TokenBrush}}}}
\author{%
Wangze Xu\textsuperscript{1}\hspace{0.7em}%
Yifan Zhan\textsuperscript{1}\hspace{0.7em}%
Yifei Liu\textsuperscript{2}\hspace{0.7em}%
Junfeng Lyu\textsuperscript{3}\hspace{0.7em}%
Xingye Hu\textsuperscript{3}\hspace{0.7em}%
Imari Sato\textsuperscript{4,1}\hspace{0.7em}%
Zhihang Zhong\textsuperscript{5*}\\[2pt]
{\normalsize \textsuperscript{1}The University of Tokyo\quad
\textsuperscript{2}Shanghai Artificial Intelligence Laboratory\quad
\textsuperscript{3}KIRI Innovations}\\
{\normalsize \textsuperscript{4}National Institute of Informatics\quad
\textsuperscript{5}Shanghai Jiao Tong University}
}

\begin{document}
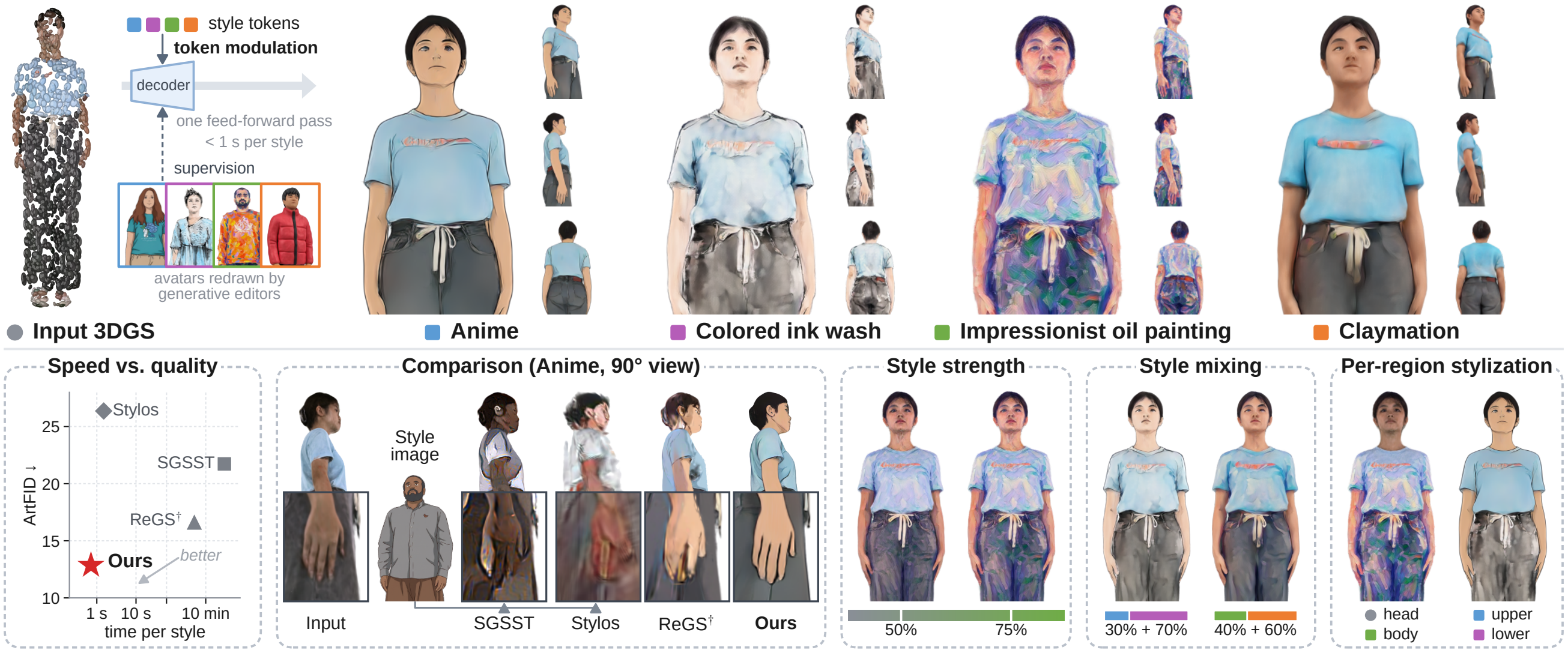
\setcaption{teaser}{\textbf{TokenBrush redraws a 3D Gaussian avatar in a chosen artistic style in a single feed-forward pass, at under a second per style.} Top: an unseen person in four styles, all from one model. Each style is produced by a learned style token that modulates the decoder. The model is trained with supervision from two thousand orbit videos of real avatars redrawn as a whole by generative editing models. Bottom: TokenBrush attains higher style fidelity (lower ArtFID) than existing methods and is far faster than the optimization-based ones. In the comparison, methods that take the style from a single style image mainly transfer its colors and patterns onto the input, whereas TokenBrush redraws the whole person (hands enlarged). TokenBrush also supports strength control, style mixing and per-region stylization without retraining. $\dagger$: given a stylized front view of the subject.}%
\twocolumn[{%
\renewcommand\twocolumn[1][]{#1}%
\maketitle
\placefloat{teaser}%
\vspace{0.5em}%
}]
{\renewcommand{\thefootnote}{*}\footnotetext[1]{Corresponding author.}}
\begin{abstract}
As photorealistic 3D Gaussian avatars become easy to obtain, there is a growing demand to present them in diverse artistic styles for games, film and telepresence.
Most existing 3D style transfer methods match the low-level features of a single style image, often through time-consuming per-scene optimization, and therefore retexture the input rather than redraw it in the style.
We present TokenBrush, a feed-forward model that redraws a 3D Gaussian avatar in a chosen artistic style in a single pass.
To restyle an avatar without losing its identity, it uses token modulation: a pretrained 3D Gaussian tokenizer compresses the avatar into discrete content tokens that capture the person's geometry and appearance, and a learned style token modulates every decoder level to decode them into stylized Gaussians.
With this design, a single model handles all its learned styles and supports strength control, style mixing and even per-region stylization, all without retraining.
To supervise such redrawing, we build a generative data engine that uses image and video editing models to turn real avatars into over two thousand paired, largely view-consistent stylized samples.
Compared with recent optimization-based and feed-forward methods, TokenBrush delivers substantially higher style fidelity and better identity preservation overall on unseen people in four artistic styles such as anime and oil painting, both in experiments and in a user study, and is far faster than the optimization-based ones, at under a second per style.
Project page: \projectpage
\end{abstract}

\section{Introduction}
\label{sec:intro}

As photorealistic 3D Gaussian avatars of real people become easy to obtain~\cite{kerbl20233d, li2024animatable, hu2024gaussianavatar, qiu2025lhm}, there is a growing demand to present them in diverse artistic styles for games, film and telepresence.
An artistic style determines how a person is depicted: anime uses thin outlines and flat shading, and claymation models the person in clay.
Stylizing an avatar therefore means \emph{redrawing} the person in the style, which may change everything from shape and shading to material and detail.
Our goal is to redraw a given avatar in a single forward pass, keeping the person recognizable and the result consistent from any viewpoint.

However, most existing 3D style transfer methods take the style from a single style image by matching its features, either through per-scene optimization~\cite{zhang2025stylizedgs, galerne2025sgsst} or with a feed-forward network~\cite{wang2025styl3r, liu2026stylos}.
In both cases, the style image shows other content, so only its low-level features such as colors and patterns are transferred.
The result is \mbox{\emph{retexturing}}: the avatar takes on these colors and patterns, but the person as a whole is not redrawn in the style.
In the example of \cref{fig:teaser}, an anime style image changes the colors of the avatar but gives it neither outlines nor flat shading, the higher-level traits that define the style.
Reference-based methods~\cite{zhang2023ref, mei2024regs} instead optimize each scene toward a stylized view of that scene itself.
This view covers a single viewpoint only and must be created for every scene and style.
Such views can be created by generative image and video editing models~\cite{brooks2023instructpix2pix, labs2025flux, wu2025qwen, jiang2025vace, xu2026id}, which can redraw a given person in a style.
3D editing methods~\cite{haque2023instruct, chen2024gaussianeditor} build on this ability by editing renderings of a scene with such a model and then optimizing the 3D representation to fit the edited views.
This procedure, however, must be run per scene, and every new person, style or style strength requires editing and fitting from scratch, which typically takes minutes or longer.
Existing methods thus either transfer only low-level colors and patterns onto a given 3D avatar without redrawing it as a whole, or redraw it only through a costly procedure for every person and style.

We present TokenBrush, a feed-forward model that redraws a 3D Gaussian avatar in a chosen artistic style in a single pass (\cref{fig:teaser}, top).
It takes only the input avatar and the choice among its learned styles, with no style image, no stylized view of the person and no optimization per style.
Its design rests on the observation that a stylized avatar combines two factors: its content, the person, which stays the same across styles, and its style, which stays the same across people.
TokenBrush therefore decouples content from style.
For the content, a pretrained 3D Gaussian tokenizer~\cite{von2026gaussiangpt} compresses the avatar into discrete content tokens that capture the person's geometry and appearance and are shared by all styles.
Each style, in turn, is represented by a learned style token, a vector that modulates the features of every decoder level~\cite{perez2018film} so that the decoder turns the content tokens into stylized Gaussians.
We call this \emph{token modulation} (\cref{fig:overview}b).
The decoder predicts every attribute of every output Gaussian anew, so a style can act on all of them, redrawing the avatar instead of retexturing it.
With token modulation, a single model not only handles all styles but also supports strength control, style mixing and even per-region stylization, all without retraining (\cref{fig:teaser}, bottom right).

To supervise such redrawing, we need examples that show real people redrawn in each style from all sides, but such examples cannot be captured.
We build a generative data engine to create them (\cref{fig:overview}a).
An image editing model redraws the front and back renderings of each avatar in the target style, and a video editing model extends them to an orbit video around the person.
Unlike 3D editing methods, which edit and optimize every scene anew, we run these models only offline to create training data, and TokenBrush needs none of them at test time.
With this engine, we turn real avatars into over two thousand paired, largely view-consistent stylized samples, with every training avatar in all four styles.
Each style is thus learned from all training avatars redrawn in it, rather than from a single style image.

Our contributions are as follows.
\begin{itemize}
    \item We propose TokenBrush, a feed-forward model that redraws a 3D Gaussian avatar in a chosen style; it uses token modulation to decouple content from style, so that a single model handles all styles and supports strength control, style mixing and per-region stylization without retraining.
    \item We build a generative data engine that turns real avatars into over two thousand paired, largely view-consistent stylized samples for training and evaluation.
    \item We show on unseen people in four styles that TokenBrush delivers substantially higher style fidelity and better identity preservation overall than three recent 3D style transfer methods~\cite{galerne2025sgsst, mei2024regs, liu2026stylos}, even when they are given a stylized front view of the test subject, while running far faster than the optimization-based ones.
    In a user study, participants consistently prefer TokenBrush over every baseline.
\end{itemize}

\section{Related Work}
\label{sec:related}

\parhead{3D style transfer.}
3D style transfer methods typically extend neural style transfer~\cite{gatys2016image} from images to 3D scenes.
Per-scene methods optimize a neural radiance field~\cite{mildenhall2020nerf} or a 3D Gaussian Splatting (3DGS)~\cite{kerbl20233d} scene toward a style image~\cite{zhang2022arf, nguyen2022snerf, zhang2025stylizedgs, galerne2025sgsst} or toward a stylized view of the scene itself~\cite{zhang2023ref, mei2024regs}, or embed features in it so that arbitrary style images can be applied without further optimization~\cite{liu2023stylerf, liu2024stylegaussian}.
Feed-forward models, which need no optimization per scene, predict stylized Gaussians directly from unposed images~\cite{wang2025styl3r, liu2026stylos, kaleta2026anystyle} or recolor the Gaussians of an existing 3DGS~\cite{fang2025a3gs, du2026optimization}.
Other methods take the style from a text prompt~\cite{howil2025clipgaussian, wynn2025morpheus} or use a diffusion model as a style prior~\cite{zhuang2025styleme3d, yang2026fantasystyle}.
Methods that take the style from a style image mostly transfer its colors and patterns onto the scene without redrawing it as a whole.
TokenBrush instead learns each style from many avatars redrawn in that style and applies it to all attributes of the Gaussians, so the avatar is redrawn in the style rather than retextured.
Some style transfer methods add control over regions~\cite{zhang2025stylizedgs, jain2024stylesplat}, over the style intensity~\cite{zhao2025tune} or over the mixing of styles~\cite{saroha2024gaussian}, but each has to be optimized or trained on the scene at hand.
In TokenBrush, such controls are operations on the style tokens (\cref{sec:control}), so they apply to any new avatar in the same forward pass.

\parhead{3D editing with generative models.}
3D editing methods lift 2D image editing to 3D: they edit renderings of a scene and fit the 3D representation to the edited views~\cite{haque2023instruct, igs2gs, chen2024gaussianeditor}.
Later work makes the edited views more consistent~\cite{chen2024dge, wu2024gaussctrl} or propagates a single edited view to the others with a video model~\cite{chen2026fast, qu2025editcast3d}.
This route must repeat the whole costly procedure for every scene and every edit (\cref{sec:intro}); the per-subject pipeline in our experiments follows it (\cref{sec:setup}).
Another line of work trains editors that need no optimization per asset and target generic 3D object assets~\cite{chen2024shap, ocal2025instyle, xia2026towards, ma2025feedforward}.
TokenBrush targets avatars of real people and runs generative editing models only offline, to create its training data.

\parhead{Stylized avatars.}
Stylizing the avatar of a given person has so far been studied mainly for faces and heads.
One group of methods builds on 3D face generators~\cite{zhang2023deformtoon3d, chen2024hyperstyle3d, zhang2026styleavatar3d} or trains a feed-forward model that maps a single photo to a stylized 3D portrait or head avatar~\cite{bai2024real, chen2026snapmoji}.
Their input is a latent code or a single photo, not a reconstructed 3D avatar.
A second group creates a stylized head avatar of a specific person by training on a video of that person~\cite{song2024texttoon, ju2025toonifygb} or by optimizing an existing head avatar for each style~\cite{nguyen2023alteredavatar}.
Beyond the head, recent methods edit a given full-body avatar with one optimization per subject and text prompt~\cite{sunagad2025tedra, zhu2026instructhumans} or transfer the style of an image to a person in a monocular video after training on that video~\cite{wang2025towards}.
TokenBrush takes a reconstructed full-body avatar as input and redraws the person in a chosen style in a single forward pass, with no optimization per style.

\parhead{3D Gaussian tokenizers and feature modulation.}
3D generative models commonly compress 3D content into compact tokens or latents~\cite{roessle2024l3dg, von2026gaussiangpt, xiang2025structured}, and latent-space editors apply an edit by changing such latents~\cite{chen2024shap, ocal2025instyle, fang2025a3gs}.
TokenBrush instead keeps the tokens of a pretrained 3D Gaussian tokenizer~\cite{von2026gaussiangpt} fixed as the content of an avatar and shares them across all styles, so a style enters only through the decoder.
Modulating the features of a network by a scale and a shift is an established way to inject a style or a condition~\cite{perez2018film}, used in 2D style transfer~\cite{dumoulin2017learned, huang2017arbitrary}, in image generation~\cite{karras2019style, garibi2025tokenverse} and in the toonification of 3D faces~\cite{zhang2023deformtoon3d}.
On Gaussian scenes, StyleGaussian~\cite{liu2024stylegaussian} and A$^3$GS~\cite{fang2025a3gs} use it to carry the statistics of a style image into the colors of the Gaussians.
Whereas they compute the modulation from a style image, TokenBrush learns one token per style from many avatars redrawn in that style, so the token captures how the style redraws a person rather than the colors of a single image.

\section{Method}
\label{sec:method}

\subsection{Overview}
\label{sec:overview}
Given a static 3DGS~\cite{kerbl20233d} reconstruction of a person and one of $K$ learned styles, TokenBrush outputs a stylized 3DGS of the same person that renders from any viewpoint.
It learns this mapping from paired samples produced by our data engine (\cref{fig:overview}a), which redraws every training person in every style.
TokenBrush models the person and the style separately (\cref{fig:overview}b), so that each style is learned from all people and each person's identity is preserved under all styles.
A frozen encoder $E$ and quantizer $Q$ compress the input 3DGS $\mathcal{G}$ into discrete content tokens $\mathbf{z} = Q(E(\mathcal{G}))$ that capture the person's geometry and appearance.
A learned style token $\mathbf{e}_k$, one per style $k$, then modulates every level of the decoder $D_\theta$, which decodes the content tokens into the stylized 3DGS $\hat{\mathcal{G}}_k$.
At test time, the model takes only the input 3DGS and the choice of style and outputs the stylized 3DGS in a single forward pass.

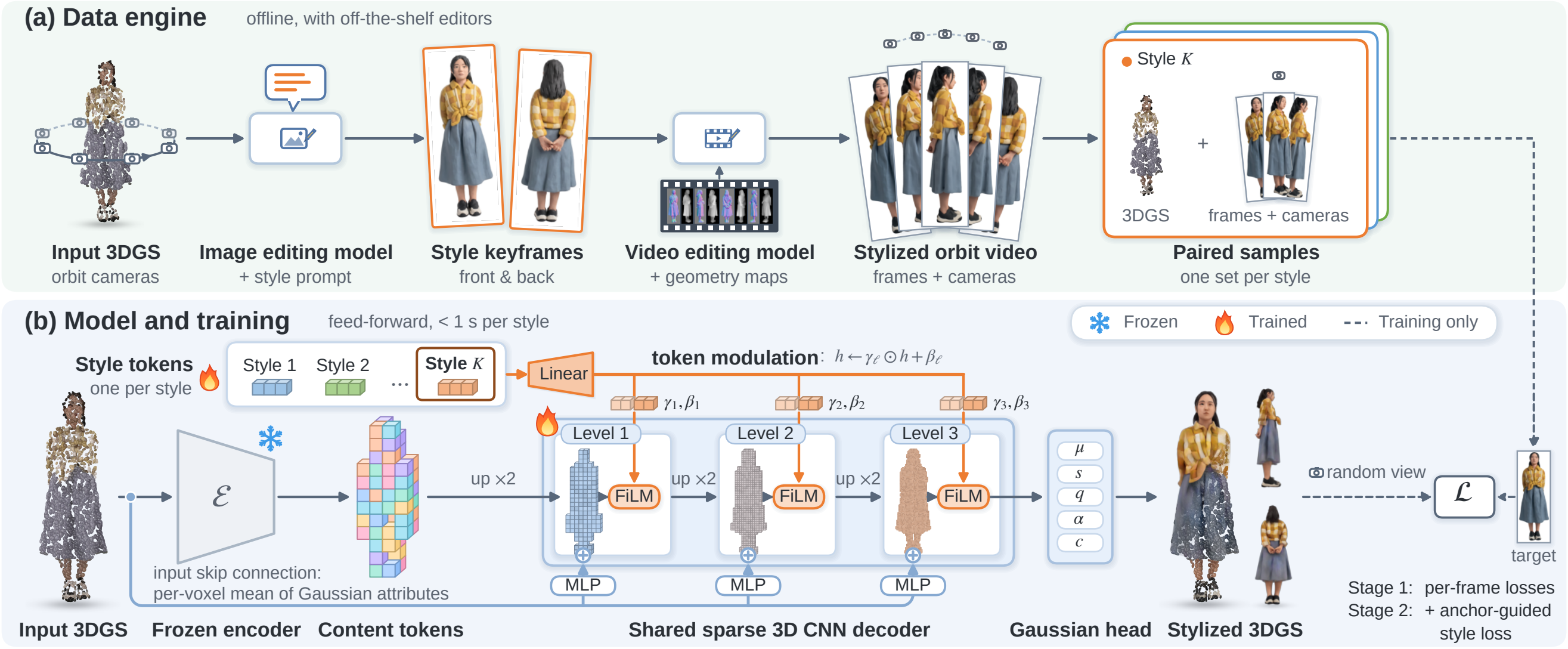
\setcaption{overview}{\textbf{Data engine and model.} (a) The data engine turns an input 3DGS into paired stylized samples with off-the-shelf image and video editing models. (b) TokenBrush decodes the content tokens into a stylized 3DGS while a learned style token modulates every decoder level.}
\placefloat{overview}

\subsection{Data Engine}
\label{sec:engine}
To supervise redrawing, we need to know what each training person looks like in each style from every viewpoint.
Yet such 3D ground truth cannot be captured for real people.
We build a data engine that generates this supervision with off-the-shelf image and video editing models (\cref{fig:overview}a).

\parhead{Anchor images.}
The engine first renders the front and the back of the input 3DGS, and an image editing model redraws both renderings under a text prompt that names the style.
We call the two results anchor images (the style keyframes in \cref{fig:overview}a) and keep them consistent with each other.

\parhead{Stylized orbit video.}
To extend the anchors to a video around the person, we derive control videos from the input 3DGS along a continuous orbit trajectory: geometry maps and a color video.
Given the anchors as keyframes, a text prompt of the same style and these control videos, a video editing model~\cite{xu2026id} outputs a stylized video of the same trajectory, with one frame per camera.

\parhead{Paired supervision.}
Each run yields one paired sample: the input 3DGS, the stylized frames with their cameras, and the two anchors.
The avatars come from two human datasets~\cite{cheng2023dna, xiong2024mvhumannet}.
We run the engine on \NUM{data.train.appearances} training avatars and on the avatars of \NUM{data.test.people} test people in each of the four styles, which yields \NUM{data.pairs.total} paired stylized samples.
Those of the test people are used for evaluation only (\cref{sec:setup}), and further details are given in the supplementary material.
The resulting frames show the full body in every element of the style, from shape and shading to material and detail, and they are aligned with the orbit cameras and largely consistent across views.

\subsection{Token Modulation}
\label{sec:tokens}
\label{sec:decoder}
The model learns from the data engine how each style redraws a person, and whatever the style, its output must remain the same person.
TokenBrush therefore represents the person independently of the style, as content tokens produced by a pretrained 3D Gaussian tokenizer~\cite{von2026gaussiangpt}.
We adapt the tokenizer to human avatars once and then freeze its encoder $E$ and quantizer $Q$.
The content tokens of a person are computed once and shared by all styles.

While the content tokens are fixed, everything that distinguishes one style from another is produced by the decoder $D_\theta$.
The decoder predicts every attribute of every output Gaussian anew from the content tokens.
A style token that modulates the decoder can therefore affect all attributes of the Gaussians, not only their colors.

\parhead{3D Gaussian tokenizer.}
The tokenizer~\cite{von2026gaussiangpt} is a sparse 3D convolutional autoencoder with vector quantization.
It operates on voxel-aligned Gaussians, one per occupied voxel of a fixed grid: its encoder maps them to a coarser grid of discrete tokens, and a multi-level decoder upsamples the tokens back to Gaussians.
These tokens were introduced as the vocabulary of an autoregressive scene generator, which requires them to retain the geometry and appearance of a scene, and we exploit this property to represent a person.
TokenBrush thus takes its input as voxel-aligned Gaussians and places its output Gaussians within the voxels that the input occupies.
A 3DGS in the usual unstructured form is converted once per person: voxelizing it directly would discard most of its Gaussians, so we refit voxel-aligned Gaussians to its renderings in a short optimization (details and timing in the supplementary material).
The released tokenizer was trained on scenes and objects and is not tuned to the fine structure of a person.
We fine-tune all of its weights, encoder $E$ and decoder, on avatars of people outside the test set, matching renderings of the decoded Gaussians to renderings of the input 3DGS with an L1 and a perceptual loss (data and schedule in the supplementary material).
The adapted tokens capture what matters for humans, such as faces, hair and garments, and the adapted decoder initializes $D_\theta$.

\parhead{Style tokens.}
Each style $k$ has one style token $\mathbf{e}_k \in \mathbb{R}^{d}$, a learnable vector with $d = 64$ dimensions that is trained together with the decoder.
A linear layer with weights $W_\ell$ and bias $\mathbf{b}_\ell$ maps the token to a per-channel scale $\gamma_\ell$ and shift $\beta_\ell$ for every decoder level $\ell$ (\cref{fig:overview}b), which modulate the features $\mathbf{h}_\ell$ of that level as in FiLM~\cite{perez2018film}:
\begin{equation}
(\gamma_\ell, \beta_\ell) = W_\ell\, \mathbf{e}_k + \mathbf{b}_\ell, \qquad
\mathbf{h}_\ell \leftarrow \gamma_\ell \odot \mathbf{h}_\ell + \beta_\ell .
\label{eq:film}
\end{equation}
We refer to this modulation by a learned token as \emph{token modulation}.
The style tokens are free parameters that are coupled only through the shared decoder.
The photorealistic token $\mathbf{e}_0$ is one more such token: it is learned in the same way and stands for the zero style, that is, no stylization.

\parhead{Input skip connections.}
To preserve the fine identity detail that the content tokens cannot hold, each decoder level also receives the input Gaussians directly.
The mean attributes of the input Gaussians in each voxel of that level pass through a small MLP and are added to the features of the level as a residual.
The residual enters before the style modulation, so the injected detail is modulated by the style as well.

\parhead{High-order SH head.}
The original decoder of the tokenizer~\cite{von2026gaussiangpt} outputs a view-independent color for every Gaussian.
Artistic styles, however, contain effects that depend on the viewpoint, such as shading and outlines along the silhouette, so an additional head predicts the high-order spherical harmonic (SH) coefficients of every Gaussian.

\subsection{Training}
\label{sec:training}
TokenBrush is trained as one model for all styles.
Its trainable parts are the tokens $\mathbf{e}_0, \dots, \mathbf{e}_K$ and the decoder $D_\theta$, which includes the linear layer of \cref{eq:film}, the skip networks and the SH head; the encoder $E$ and the quantizer $Q$ stay frozen (\cref{sec:tokens}).
Each training step draws a training person together with one style or the photorealistic token, and a few cameras of the orbit.
A paired sample provides the stylized frames $I_t$ with their cameras $\pi_t$ and the anchors $A^{\mathrm{f}}$ and $A^{\mathrm{b}}$ of the front and the back.
The stylized 3DGS $\hat{\mathcal{G}}_k$ is rendered at these cameras, $\hat{I}_t = \mathcal{R}(\hat{\mathcal{G}}_k, \pi_t)$, and compared with the frames.
The photorealistic token is trained alongside, with renderings of the input 3DGS as its targets, so that the decoder still reconstructs the input and the controls of \cref{sec:control} have a zero-style end point.

\parhead{Training objectives.}
The loss on a frame is
\begin{equation}
\mathcal{L} = \mathcal{L}_{\mathrm{rec}} + \lambda_{\mathrm{perc}}\, \mathcal{L}_{\mathrm{perc}} + \lambda_{\mathrm{style}}\, \mathcal{L}_{\mathrm{style}} ,
\label{eq:loss}
\end{equation}
where $\mathcal{L}_{\mathrm{rec}}$ is the L1 distance between $\hat{I}_t$ and $I_t$, and $\mathcal{L}_{\mathrm{perc}}$ the distance between their VGG features~\cite{johnson2016perceptual}.
The style term $\mathcal{L}_{\mathrm{style}}$ is the distance between $S(\hat{I}_t)$ and $S(I_t)$, where $S(\cdot)$ denotes the Gram matrices of these features over the pixels of the person~\cite{gatys2016image}.
Its target is the same person already redrawn in the style, not an unrelated style image as in statistics-matching style transfer.
Steps for the photorealistic token use the first two terms only.

\parhead{Two-stage training.}
The anchors are the direct output of the image editing model and show each style at full strength, while the video frames inherit the style from them.
We therefore replace the target $S(I_t)$ of the style term with
\begin{equation}
S_t^{\star} = (1-\rho)\, S(I_t) + \rho\, S(A_t) .
\label{eq:anchor}
\end{equation}
Here $A_t \in \{A^{\mathrm{f}}, A^{\mathrm{b}}\}$ is the anchor on the side of the person that camera $\pi_t$ faces, and $\rho \in [0, 1]$ is the anchor weight.
Stage one uses $\rho = 0$, so all three terms compare the rendering with the frame.
A short stage two continues with a larger $\lambda_{\mathrm{style}}$ and $\rho > 0$, which adds the anchor-guided style loss.
Further details are given in the supplementary material.

\subsection{Style Control}
\label{sec:control}
TokenBrush is trained to redraw a person in one of its styles.
Token modulation also gives the model three controls at test time, without retraining: the strength of a style, mixtures of styles, and different styles for different parts of the body (\cref{fig:ctrl}).
Strength and mixing combine style tokens into a token $\mathbf{e}$ that replaces $\mathbf{e}_k$ in \cref{eq:film}.
The map in \cref{eq:film} is affine in the token, so a combination of tokens whose weights sum to one yields the same combination of modulation parameters.
Although the decoder is trained only at the learned tokens, we find that it decodes such combinations into coherent intermediate results.

\parhead{Style strength.}
Interpolating between the photorealistic token $\mathbf{e}_0$, which stands for the zero style, and a style token $\mathbf{e}_k$ sets the strength $w \in [0, 1]$ of style $k$, from a reconstruction of the input at $w = 0$ to the full style at $w = 1$:
\begin{equation}
\mathbf{e} = (1-w)\, \mathbf{e}_0 + w\, \mathbf{e}_k .
\label{eq:strength}
\end{equation}

\parhead{Style mixing.}
A convex combination of tokens blends styles:
\begin{equation}
\mathbf{e} = \sum_{k=1}^{K} w_k\, \mathbf{e}_k, \qquad w_k \ge 0, \quad \sum_{k} w_k = 1 .
\label{eq:mix}
\end{equation}
Two styles can thus be mixed at any ratio, and more styles in the same way; such blending of learned style parameters has been shown for 2D style transfer~\cite{dumoulin2017learned}.

\parhead{Per-region stylization.}
The modulation of \cref{eq:film} can differ from voxel to voxel, so different parts of the body can be drawn with different tokens.
A 2D human parser~\cite{khirodkar2024sapiens} labels renderings of the input 3DGS with body parts such as hair, skin and individual garments, and we lift these labels to the input Gaussians.
Every voxel of every decoder level then takes the token assigned to the part at its location, with a soft transition at part boundaries.
For example, a head can stay photorealistic on a stylized body, or the top and the pants can be drawn in two styles (\cref{fig:teaser,fig:ctrl}).

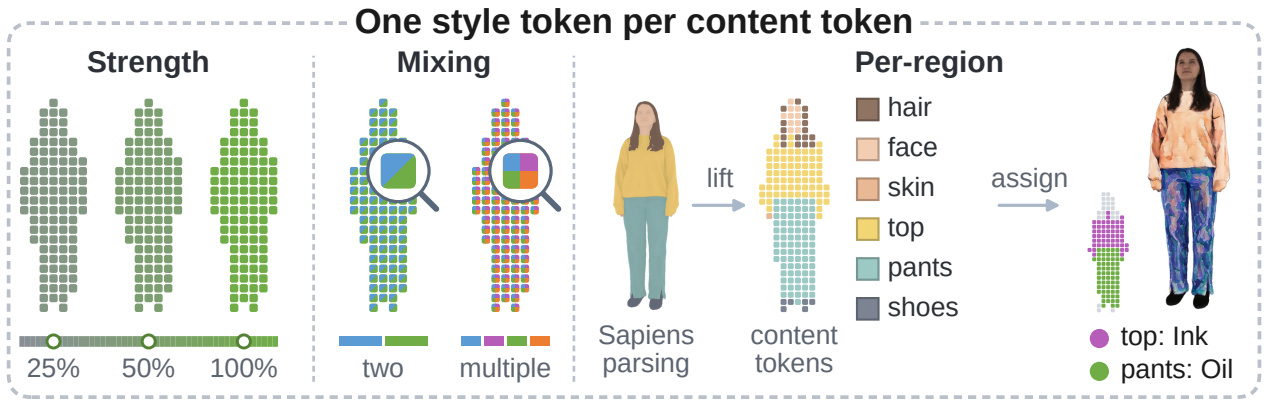
\setcaption{ctrl}{\textbf{Style control.} How style tokens are assigned under the three controls, with a per-region result on an unseen person.}
\placefloat{ctrl}

\section{Experiments}
\label{sec:exp}

\setcaption{tab_main}{\textbf{Comparison with existing methods} on unseen test people. Bold and underline mark the best and second best in the top group.}
\placefloat{tab_main}
\subsection{Experimental Setup}
\label{sec:setup}
\parhead{Data and styles.}
Of the \NUM{data.pairs.total} paired samples of \cref{sec:engine}, TokenBrush is trained on those of the \NUM{data.train.appearances} training avatars and evaluated on those of the \NUM{data.test.people} test people, each in all four styles.
The test people are unseen: neither they nor their garments appear in any training avatar.
All experiments use $K = 4$ styles: anime, colored ink wash (ink), impressionist oil painting (oil) and claymation (clay).
We compute all metrics on a held-out orbit of 296 views, whose cameras are placed lower than the training orbit and tilted upward by 20$^\circ$, so every evaluated view is novel for all methods.

\parhead{Metrics.}
Following prior work on 3D style transfer~\cite{galerne2025sgsst, liu2026stylos}, we measure style fidelity and multi-view consistency, and additionally evaluate identity preservation, which is essential for human avatars.
Style fidelity is measured by ArtFID~\cite{wright2022artfid}, $(1 + \mathrm{LPIPS})(1 + \mathrm{FID})$, where FID compares the stylized renderings with a style set (the front anchors of all test people in that style) and LPIPS~\cite{zhang2018lpips} compares each rendering with the input rendering of the same view.
Identity preservation is the ArcFace~\cite{deng2019arcface} cosine similarity between the faces in the stylized and the input rendering, averaged over the views that show the face.
For reference, two different test people score \NUM{eval.arcface.impostor} on average.
Long-range consistency (Cons.) is the foreground LPIPS distance between a view and the view seven frames away, warped onto it by optical flow~\cite{teed2020raft} (lower is better).
The consistency score favors smooth results with little texture, and the identity similarity is maximal for the unstylized input.
Both are therefore meaningful only in conjunction with ArtFID.
Time per style is the time to stylize one input in one style on a single NVIDIA RTX 6000 Ada GPU, excluding the one-time preparation of the input per person.
\looseness=-1

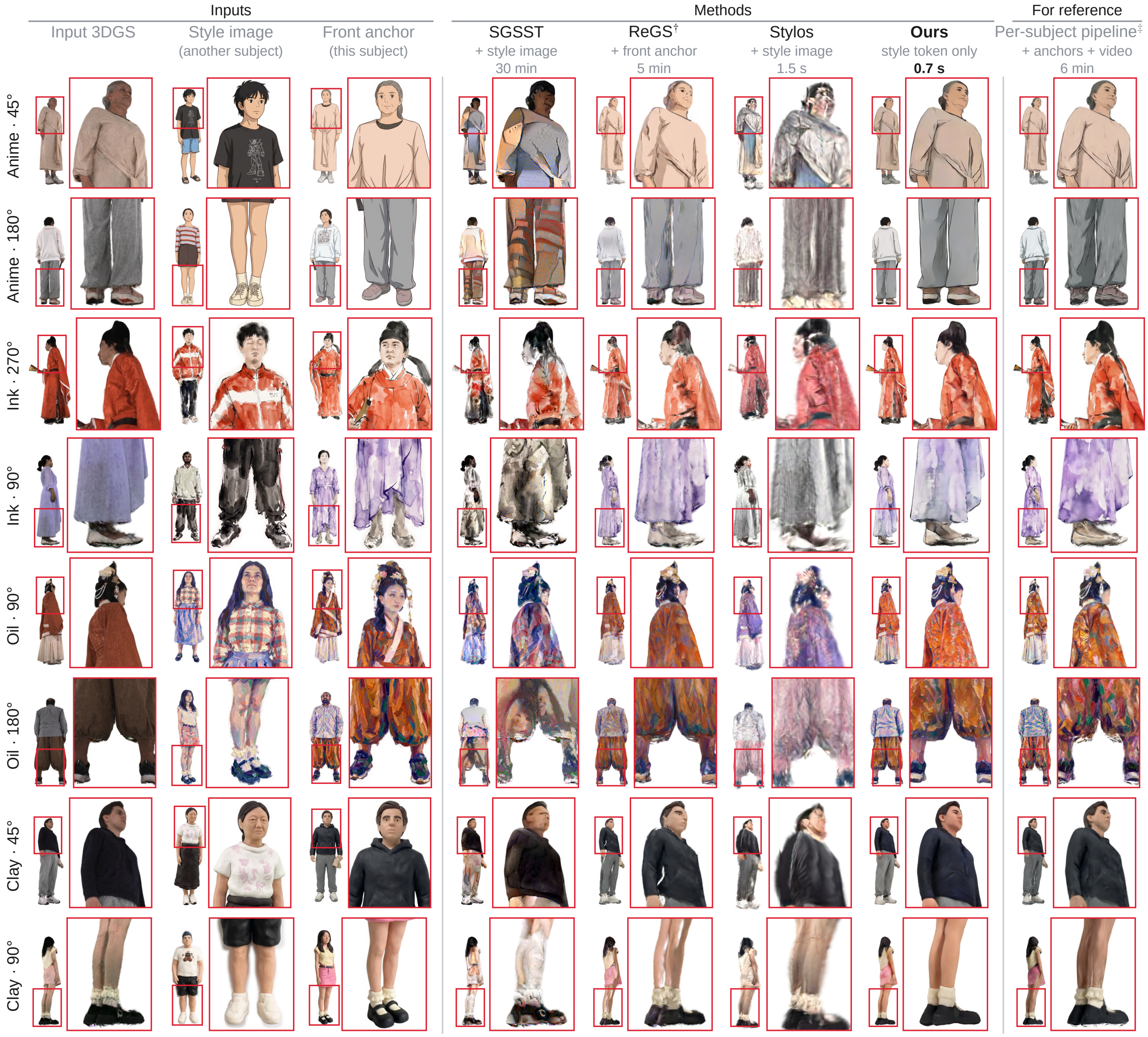
\setcaption{qual}{\textbf{Qualitative comparison} on unseen test people at held-out views; row labels give the style and the azimuth from the anchor view.}
\placefloat{qual}
\parhead{Baselines.}
We compare with three recent methods that represent different approaches to 3D style transfer: SGSST~\cite{galerne2025sgsst} optimizes a scene toward a style image, ReGS~\cite{mei2024regs} optimizes a scene toward a stylized reference view, and Stylos~\cite{liu2026stylos} is a feed-forward model that takes multi-view images and a style image.
All baselines use their official implementations with default hyperparameters, and all methods receive the same input 3DGS and cameras.
In the main comparison, each method runs in its native setting.
SGSST and Stylos take a style image, which shows the style on other content.
We use the front anchor of another test person in the same style.
ReGS requires a stylized view of the scene itself, so we provide the front anchor of the test subject.
TokenBrush receives only the choice of style.
The baselines are thus given images from the style set of ArtFID itself, which TokenBrush never sees.
In a further comparison, the style image of SGSST and Stylos is the front anchor of the test subject itself, which already shows this subject in the target style.
Methods given this anchor are marked with $\dagger$.
Such an anchor requires running the image editing model for every subject and style, a cost that the reported times do not include.
As a reference, the per-subject pipeline ($\ddagger$) runs our data engine on the test subject and fits a 3DGS to the stylized video, following the route of the 3D editing methods discussed in \cref{sec:related}.
The row \emph{No stylization} evaluates the input 3DGS itself.

\parhead{Implementation details.}
We train with Adam~\cite{kingma2015adam} at a base learning rate of $2\times10^{-4}$.
Each step processes four training samples, one per GPU, with six views each at $540\times960$.
Stage one runs for 62{,}500 steps and stage two for a further 5{,}000 steps.
Training one model takes under 9~hours on four NVIDIA H20 GPUs.
All TokenBrush results average two models trained with different seeds.
Further details are given in the supplementary material.

\subsection{Comparison with Existing Methods}
\label{sec:comparison}
In the main comparison (\cref{tab:main}), TokenBrush achieves the best style fidelity on three styles and matches ReGS on oil.
Averaged over the four styles, its ArtFID is \NUM{main.artfid.avg.ours}, against \NUM{main.artfid.avg.regs} for ReGS, \NUM{main.artfid.avg.sgsst} for SGSST and \NUM{main.artfid.avg.stylos} for Stylos.
On clay, all three baselines even score worse than the unstylized input.
The identity similarity of TokenBrush is the highest on three styles.
On oil, ReGS is ahead owing to the views near its anchor.
This score compares faces only.
In the user study (\cref{sec:userstudy}), which asks about the whole person, participants find TokenBrush more faithful than every baseline, including ReGS away from its anchor.
In long-range consistency, TokenBrush is on average comparable to SGSST and Stylos.
ReGS is slightly more consistent, but at a considerably lower style fidelity on three of the four styles.
TokenBrush is also far faster than the optimization-based SGSST and ReGS, and similar in speed to the feed-forward Stylos.
Relative to the per-subject pipeline ($\ddagger$), TokenBrush is comparable in style fidelity, slightly behind in identity and more consistent.
The per-subject pipeline must generate two anchors and a stylized video and fit a 3DGS for every person and style, which takes minutes even without counting the anchors, whereas TokenBrush needs only a single forward pass per style.

In most rows of \cref{fig:qual}, SGSST carries the colors and patterns of its style image over to the subject, such as the stripes of a shirt onto the pants in the second row, and the blurry results of Stylos drift toward those colors as well.
This is the retexturing discussed in \cref{sec:intro}.
ReGS keeps the colors of the subject, which its anchor provides, but the style weakens away from the anchor view: in the back view of the second row, the outlines of the anime style are largely missing.
TokenBrush redraws the person in each style from every view (see the supplementary video), with clean outlines in anime, soft washes in ink, visible strokes in oil and smooth surfaces in clay.

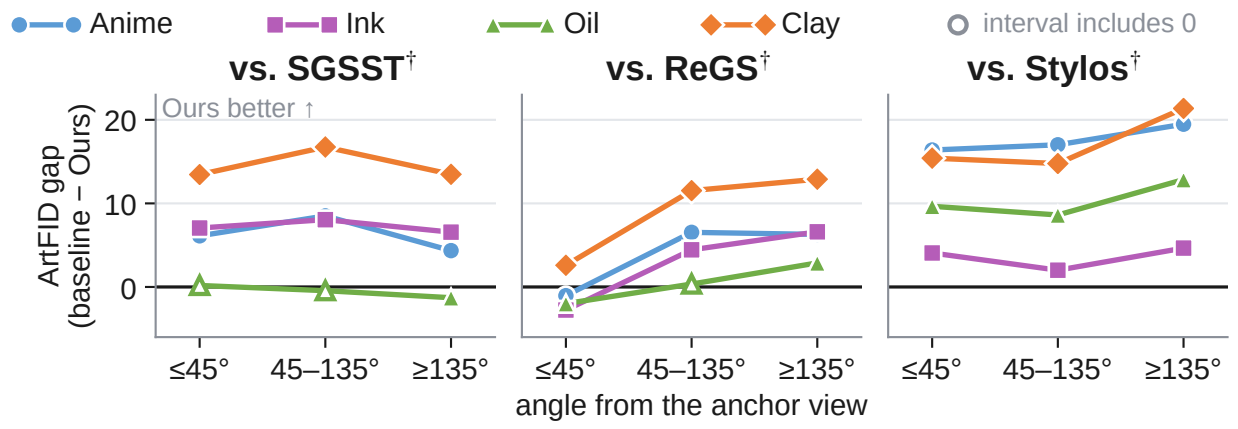
\setcaption{fig_view}{\textbf{Style gap by viewing angle.} ArtFID gap between each baseline ($\dagger$) and Ours in three segments of the held-out orbit.}
\placefloat{fig_view}
To further test the baselines with more information, we give SGSST and Stylos the front anchor of the test subject itself (second group of \cref{tab:main}).
Even then, both stay behind TokenBrush overall.
In style fidelity, Stylos remains behind on every style and SGSST on three.
On oil, SGSST is slightly ahead.
When style fidelity is analyzed by the angle from the anchor view (\cref{fig:view}), ReGS is ahead near its anchor on three styles, but TokenBrush leads at the side and at the back, except on oil at the side, where the two are on par.
The supplementary material gives further comparisons and also shows TokenBrush on avatars reconstructed from a single image, an input type it never saw in training.

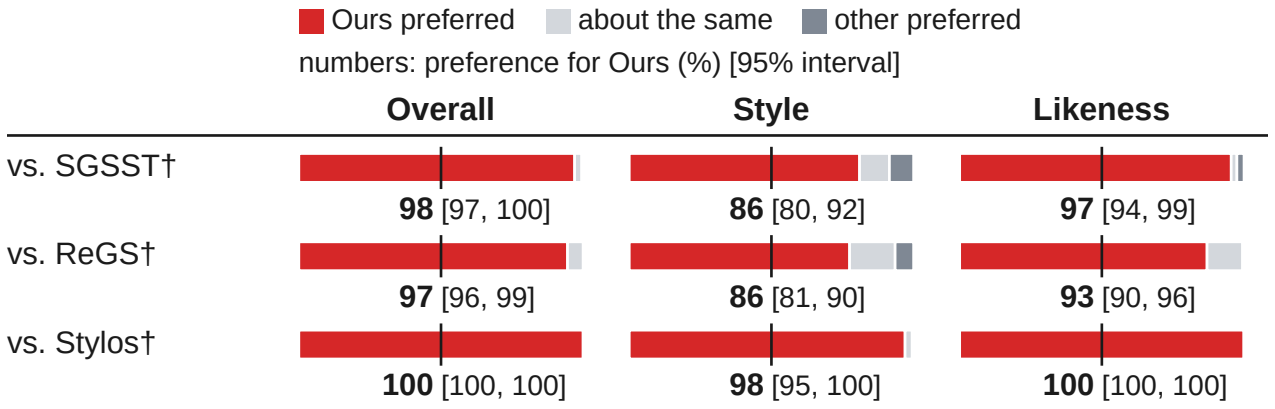
\setcaption{fig_user}{\textbf{User study.} Preference for Ours over each baseline ($\dagger$).}
\placefloat{fig_user}
\subsection{User Study}
\label{sec:userstudy}
In each trial of our user study, videos along the held-out orbit show the input of a test person next to the results of TokenBrush and of one baseline in random left-right order.
Participants answer three questions: which result is better in overall look and quality, which better matches the style shown by reference examples of other people, and which portrays the person more faithfully.
All three baselines receive the front anchor of the test subject (rows marked $\dagger$ in \cref{tab:main}), whereas TokenBrush receives only the choice of style.
Near the anchor view, ReGS reproduces the image it was given.
To assess the 3D result rather than this image, we compare TokenBrush and ReGS on the views more than 45$^\circ$ away from the anchor.
Each of the \NUM{study.people.valid} participants completed 20 trials.
Participants prefer TokenBrush over every baseline on all three questions (\cref{fig:user}), with preference rates between \NUM{study.pref.min}\% and \NUM{study.pref.max}\%.
This rate is the mean score of the answers, with 1 for TokenBrush, 0.5 for \emph{about the same} and 0 for the baseline.
The supplementary material shows the interface.

\subsection{Style Control}
\label{sec:controllability}
\Cref{fig:teaser} (bottom right) shows the three controls of \cref{sec:control} on an unseen person, all produced by the model of \cref{tab:main} without retraining.
Intermediate strengths give results between the input and the full style.
Mixtures of two styles blend the two coherently.
Per-region stylization draws the top and the pants of one person in two different styles while the rest stays photorealistic (\cref{fig:ctrl}), or keeps a photorealistic head on a stylized body (\cref{fig:teaser}).
More results are given in the supplementary material and video.

\subsection{Ablation Study}
\label{sec:ablation}
\Cref{tab:abl} compares the full model with variants that each change one design, and \cref{fig:abl} shows examples.
In row~(d), the style token may change only colors: the variant is trained like the full model, but positions, scales, rotations and opacities are those decoded with the photorealistic token.
Style fidelity then drops the most among all variants.
Identity and consistency improve because the geometry stays photorealistic, but the strokes are merely painted onto the unchanged surface (\cref{fig:abl}d and the supplementary material).
Restricted to colors, the model thus retextures the avatar instead of redrawing it.
Without stage two (row~c), style fidelity is lower and identity slightly higher.
Continuing stage one for the same number of steps (row~e) gives the same result, so the gain stems from the objective of stage two and not from longer training (\cref{fig:abl}c).
Without the input skip connections (row~a), identity drops the most and colors drift from the input, such as the jacket in \cref{fig:abl}a.
Without the high-order SH head (row~b), color cannot vary with the viewpoint.
The averaged metrics change little, but the outlines of anime, which should follow the silhouette of the current view, are baked into the surface and appear as dark lines along the legs (\cref{fig:abl}b).
Row~(f) trains one model per style with the same total training budget.
On average, they are not better on any metric, and only the shared model supports mixing and per-region stylization across styles.

\setcaption{tab_abl}{\textbf{Ablation study.} Averages over the four styles on unseen test people; gray rows are reference variants.}
\placefloat{tab_abl}

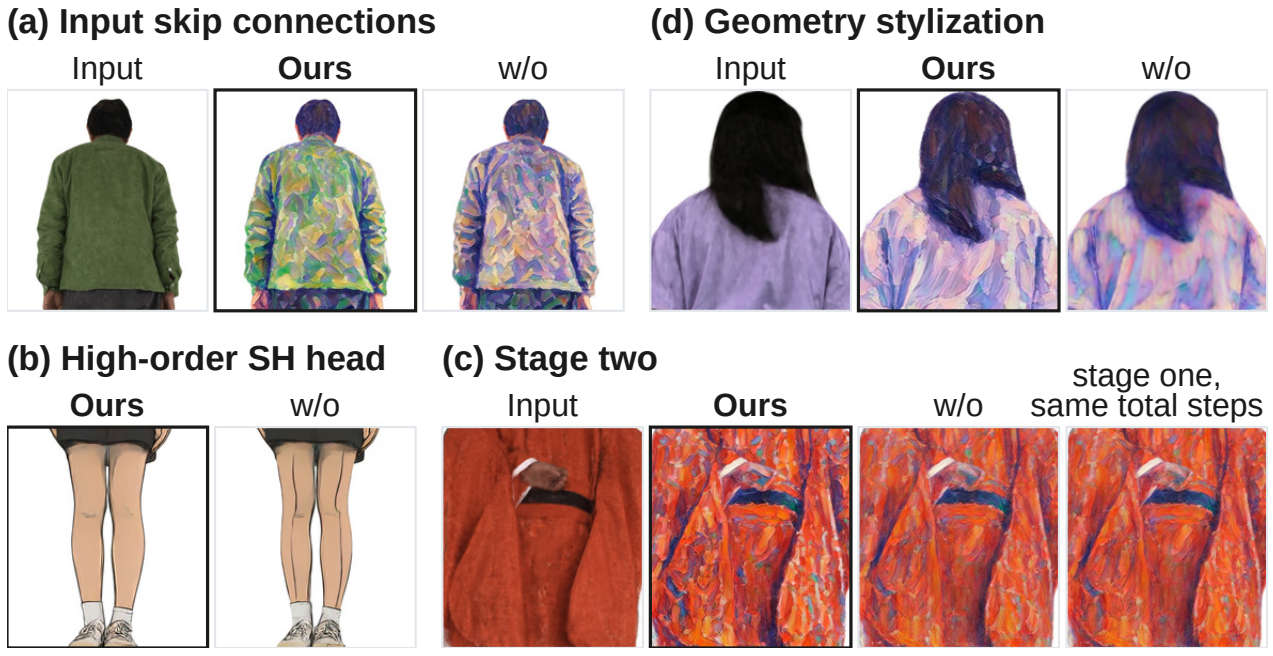
\setcaption{fig_abl}{\textbf{Ablation examples.} Each group compares Ours with the variant without the named design: (a, c, d) oil, (b) anime.}
\placefloat{fig_abl}

\section{Conclusion}
\label{sec:conclusion}
We presented TokenBrush, a feed-forward model that redraws a 3D Gaussian avatar in a chosen style instead of retexturing it.
Trained on paired samples from a generative data engine, it uses token modulation, with content tokens from a pretrained 3D Gaussian tokenizer and a learned style token that modulates every decoder level.
On unseen people, TokenBrush delivers substantially higher style fidelity and better identity preservation overall than recent 3D style transfer methods while running far faster than the optimization-based ones, and participants of a user study consistently prefer it.
It also supports strength control, style mixing and per-region stylization without retraining.

\parhead{Limitations and future work.}
TokenBrush currently supports static avatars and its learned styles, as a new style needs new data and training, and its quality can improve with the editing models behind its supervision.
Future work includes styles from less data, animatable avatars and scenes.

\label{main:end}%
\makeatletter\immediate\write\@auxout{\string\gdef\string\contentpages{\the\numexpr\value{page}-1\relax}}\makeatother%
{
    \small
    \bibliographystyle{ieeenat_fullname}
    \bibliography{main}
}

\ifappendsupp
\clearpage
\makeatletter\immediate\write\@auxout{\string\gdef\string\mainpages{\the\numexpr\value{page}-1\relax}}\makeatother%
\setcounter{section}{0}\renewcommand{\thesection}{\Alph{section}}
\setcounter{figure}{0}\renewcommand{\thefigure}{S\arabic{figure}}
\setcounter{table}{0}\renewcommand{\thetable}{S\arabic{table}}
\setcounter{equation}{0}\renewcommand{\theequation}{S\arabic{equation}}
\maketitlesupplementary

\makeatletter
\providecommand{\suppinline}{%
  \renewenvironment{figure*}[1][]{\def\@captype{figure}}{\par}%
  \renewenvironment{figure}[1][]{\begin{minipage}[t]{\columnwidth}\vspace{0pt}\def\@captype{figure}}{\end{minipage}}%
  \renewenvironment{table*}[1][]{\def\@captype{table}}{\par}%
  \renewenvironment{table}[1][]{\begin{minipage}[t]{\columnwidth}\vspace{0pt}\def\@captype{table}}{\end{minipage}}}
\makeatother
\makeatletter
\providecommand{\mainref}[1]{\@ifundefined{mainref@#1}{\TODO{mainref #1}}{\@nameuse{mainref@#1}}}
\@namedef{mainref@tab:main}{Tab.~1}
\@namedef{mainref@tab:abl}{Tab.~2}
\@namedef{mainref@fig:qual}{Fig.~4}
\@namedef{mainref@fig:user}{Fig.~6}
\makeatother
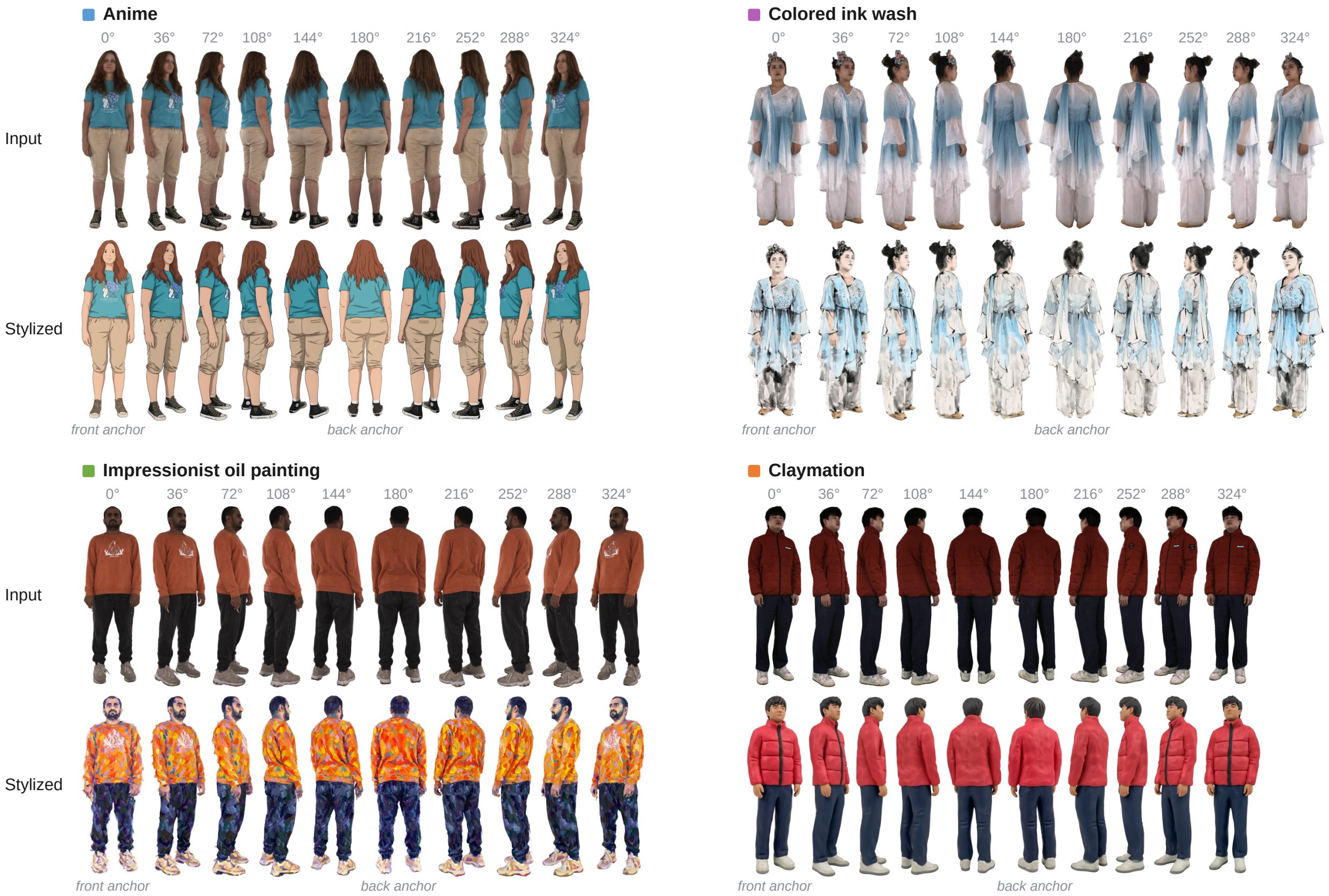
\setcaption{supp_fig_data}{\textbf{Paired samples from the data engine.} Renderings of four training avatars and, at the same cameras, their anchors ($0^\circ$ and $180^\circ$) and frames of the stylized orbit video.}
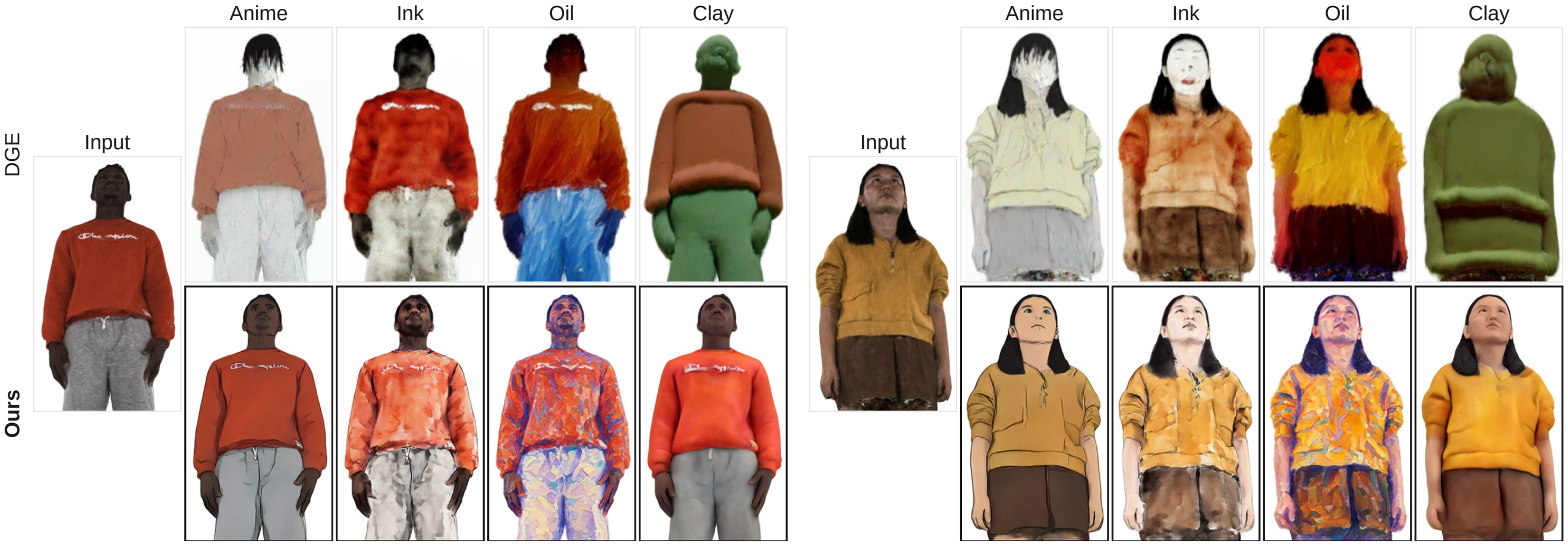
\setcaption{supp_fig_dge}{\textbf{Qualitative comparison with DGE.} The input, DGE and Ours in the four styles.}
\setcaption{supp_tab_main}{\textbf{Comparison with existing methods, all metrics.} The complete version of \mainref{tab:main} of the main paper, one block per style, on the unseen test people. An asterisk marks a significant difference to Ours.}
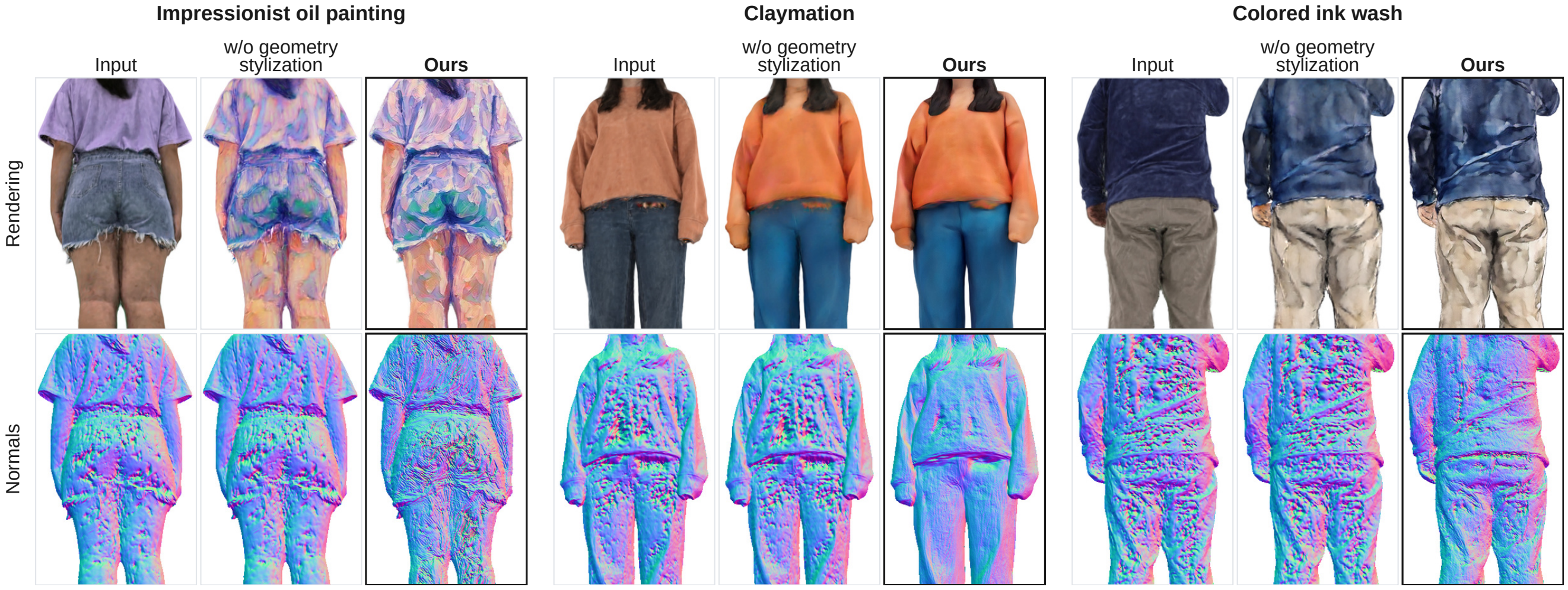
\setcaption{supp_fig_geom}{\textbf{Surface normals.} Renderings and normal maps of the input, the variant without geometry stylization, and Ours.}
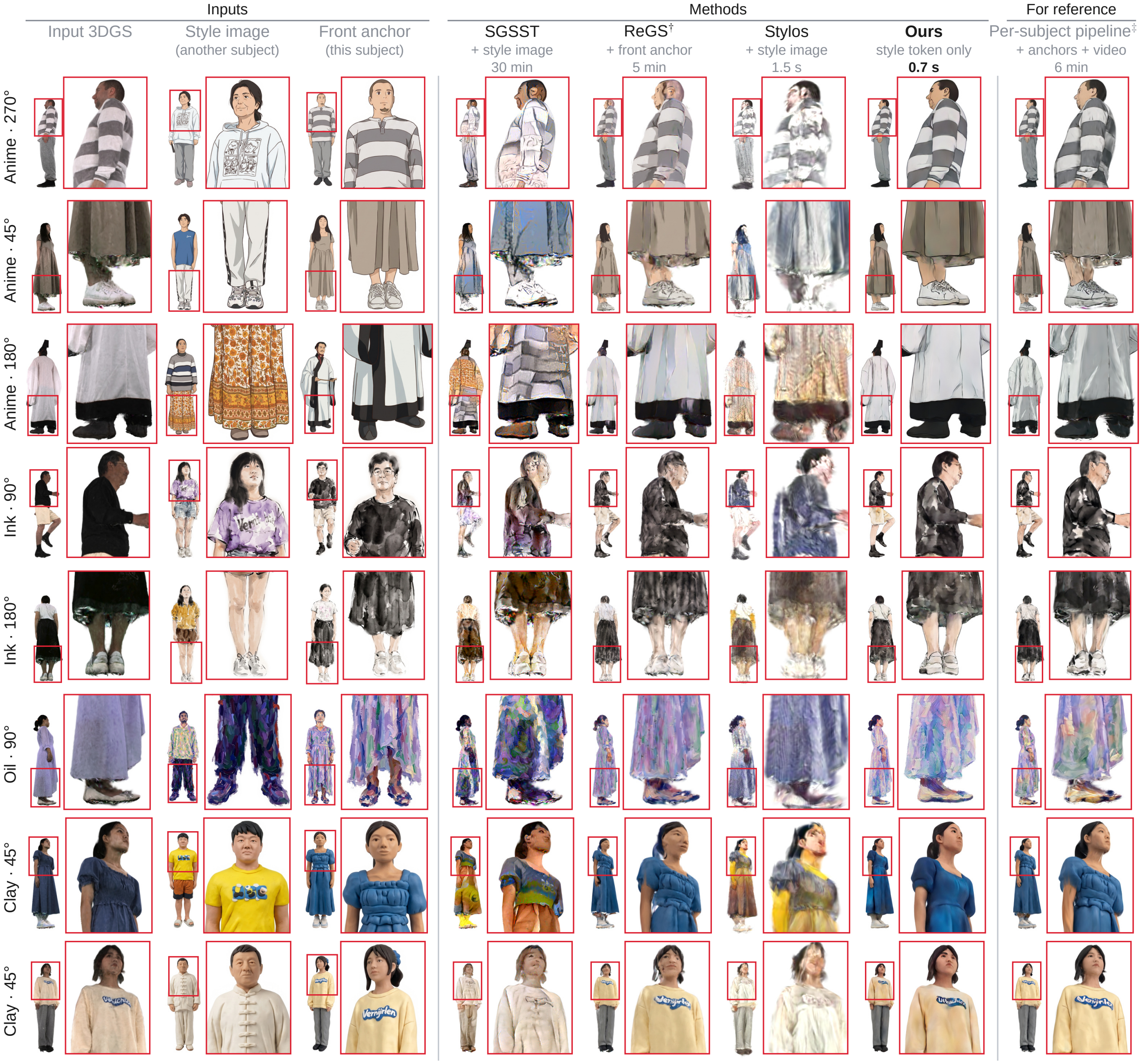
\setcaption{supp_qual_more}{\textbf{More qualitative comparisons.} Eight further unseen test people in the main comparison, laid out as \mainref{fig:qual} of the main paper.}
\setcaption{supp_tab_dge}{\textbf{Comparison with a 3D editing method.} DGE and Ours on the unseen test people, with the metrics of the main paper.}
\setcaption{supp_tab_geom}{\textbf{Changes of the Gaussian attributes.} Median change between the decodings with the photorealistic token and with a style token, on the unseen test people.}
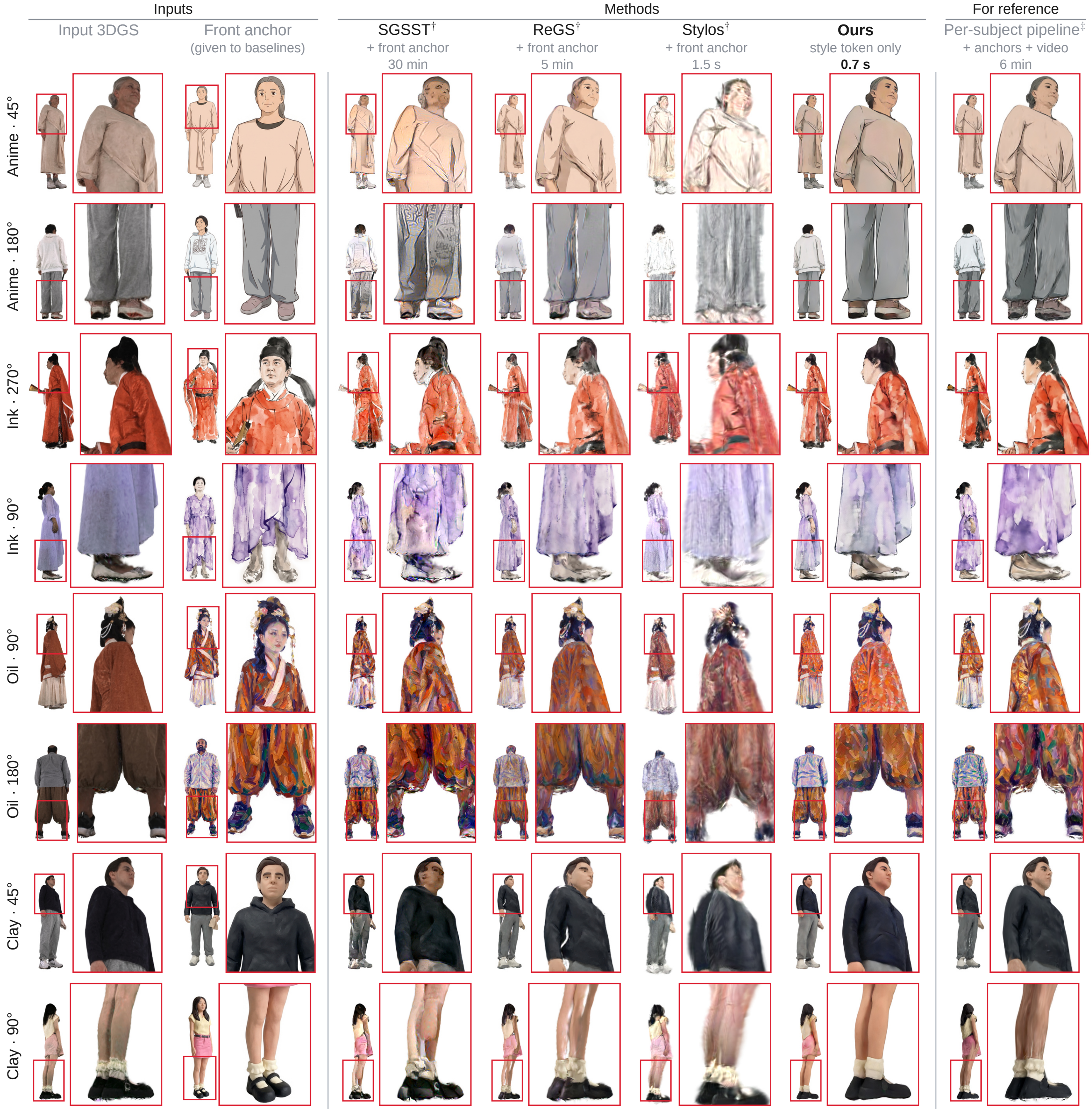
\setcaption{supp_qual_further}{\textbf{Qualitative comparison with the front anchor given to the baselines.} The people and views of \mainref{fig:qual} in the main paper, with SGSST and Stylos given the front anchor of the test subject ($\dagger$).}
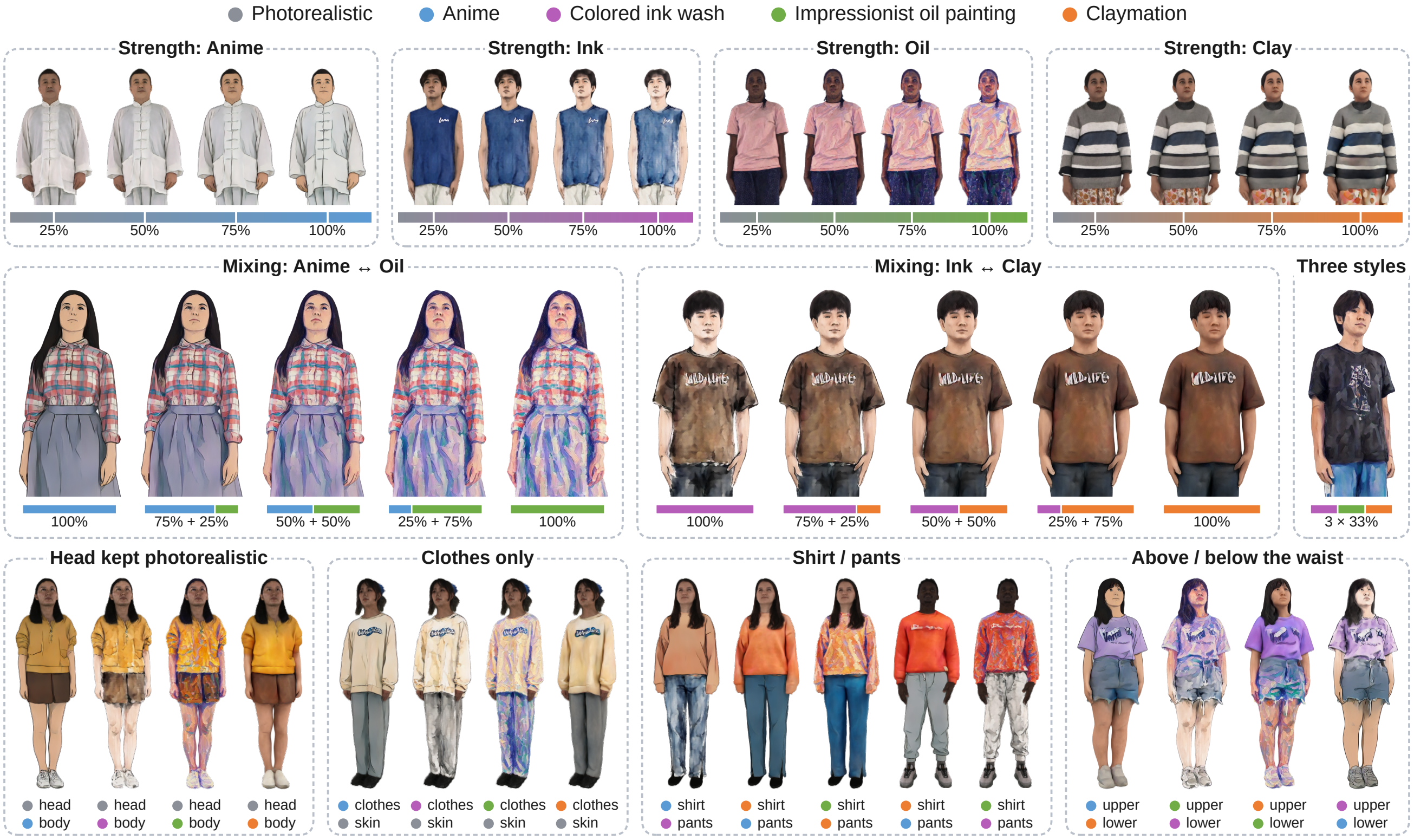
\setcaption{supp_ctrl}{\textbf{More control results.} Strength, mixing and per-region stylization on further unseen people. The dots under each panel give the style of each part.}
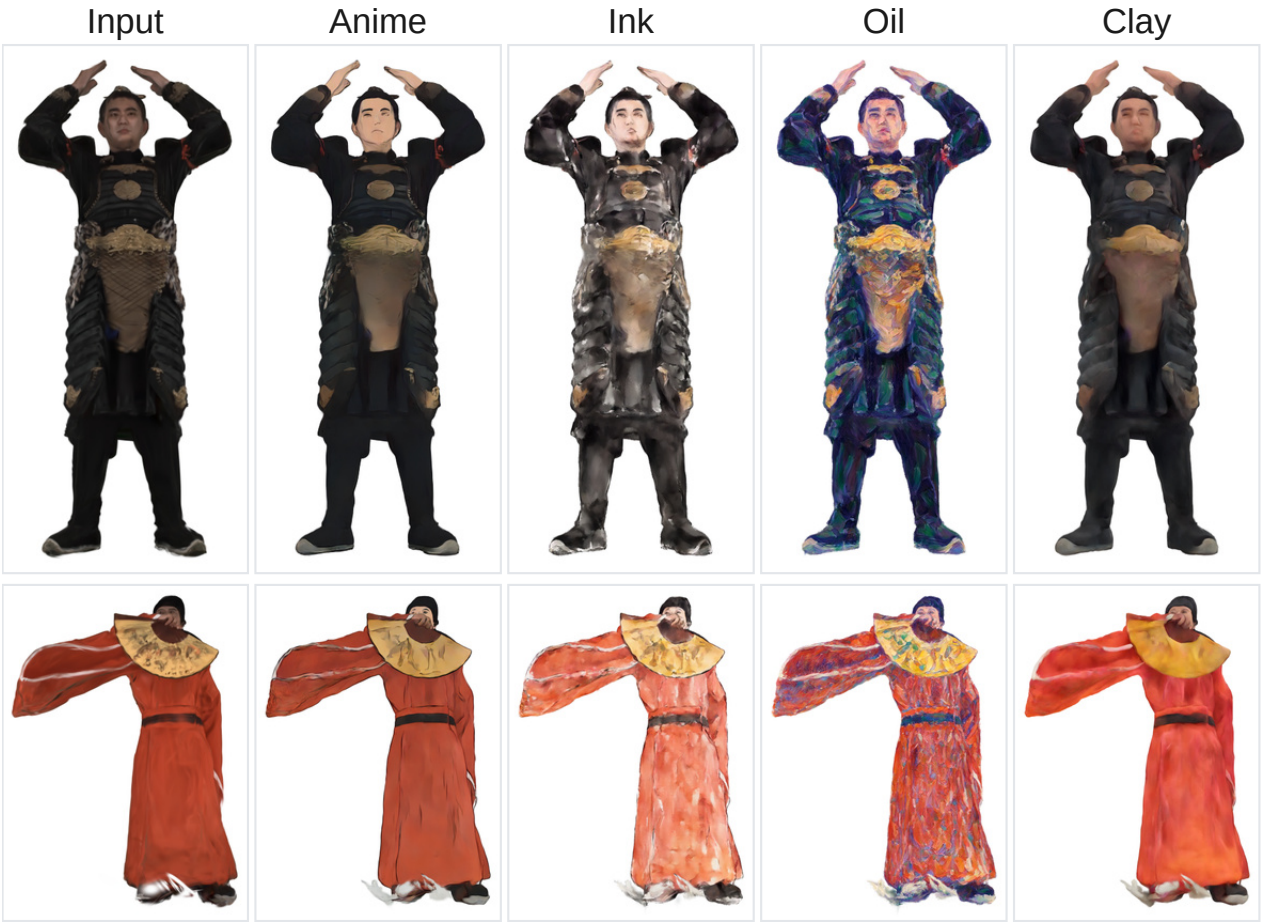
\setcaption{supp_fig_pose}{\textbf{Other poses.} Two unseen test people with raised and with spread arms, restyled by TokenBrush in the four styles.}
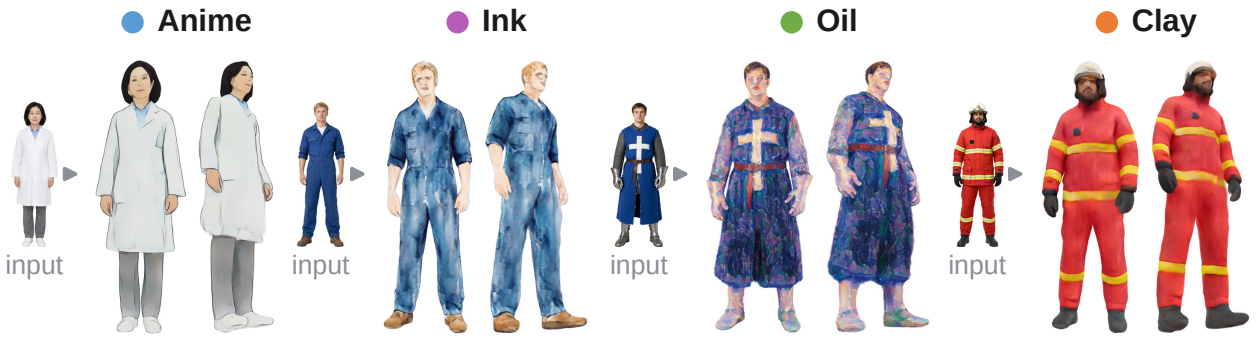
\setcaption{wild}{\textbf{Single-image input.} Avatars reconstructed from a single image and restyled by TokenBrush in the four styles.}
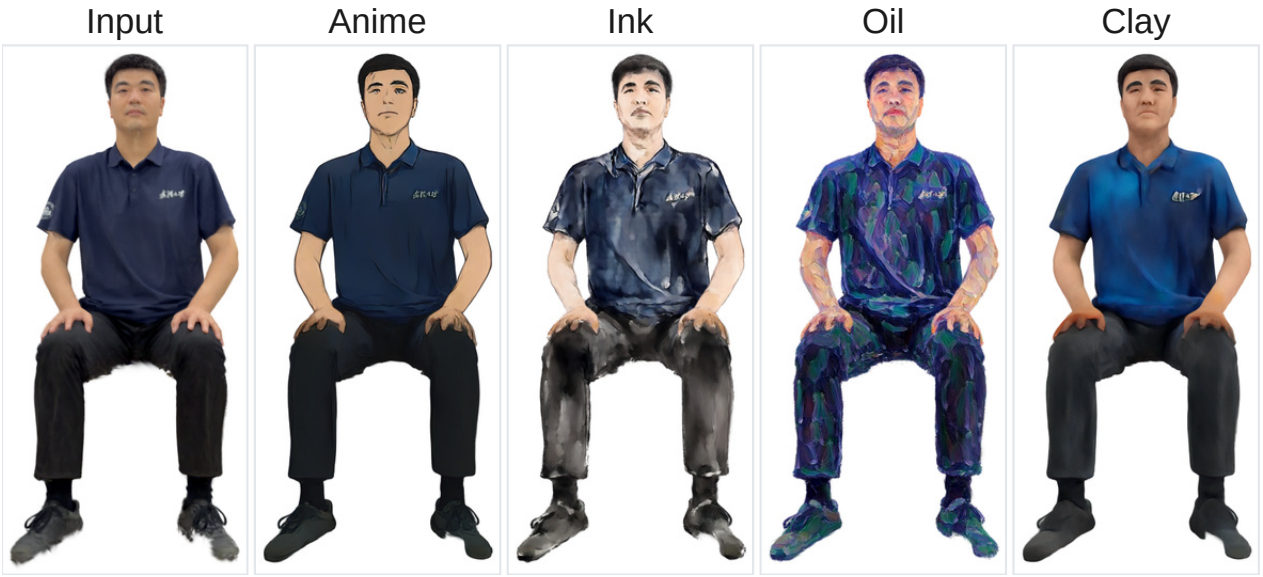
\setcaption{supp_fig_capture}{\textbf{In-the-wild input.} A seated person captured with a phone and restyled by TokenBrush in the four styles. Scan: ``\href{https://superspl.at/scene/14470547}{Human Portrait}'' by Seeget3D on SuperSplat, \href{https://creativecommons.org/licenses/by/4.0/}{CC BY 4.0}.}
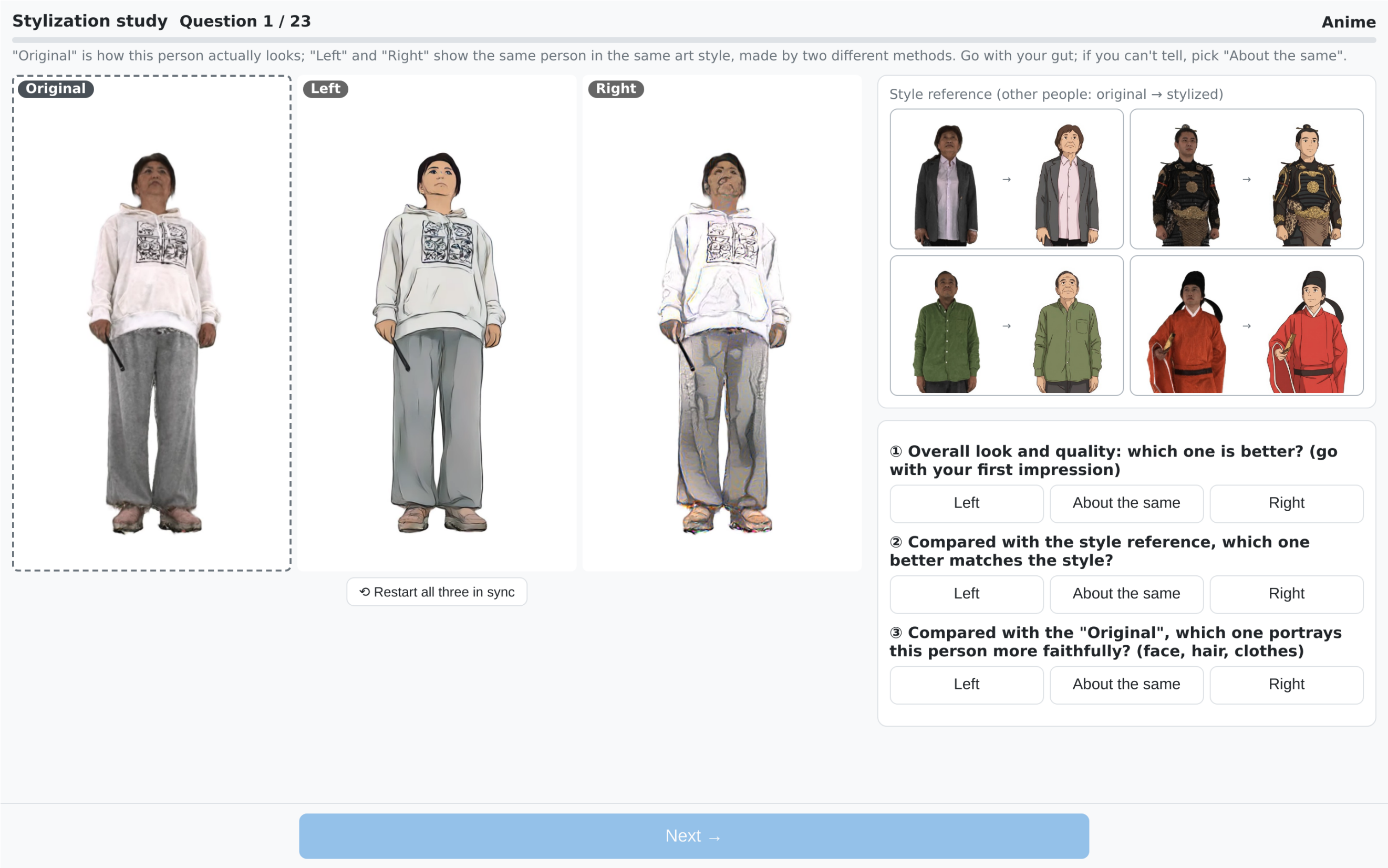
\setcaption{supp_study_ui}{\textbf{User study interface.} The input and the two results as synchronized orbit videos in random left-right order, style references of other people, and the three questions.}
\begin{figure*}[t]
\begingroup\suppinline
\linewidth=0.963\linewidth
\placefloat{supp_fig_data}
\vspace{-12pt}
\endgroup
\end{figure*}
\begin{figure*}[t]
\begingroup\suppinline
\placefloat{supp_study_ui}
\vspace{12pt}
\placefloat{supp_fig_dge}
\endgroup
\end{figure*}
\begin{figure*}[p]
\vbox to \textheight{\suppinline
\placefloat{supp_tab_main}
\vfil
\placefloat{supp_fig_geom}
\par\vfil}%
\end{figure*}
\begin{figure*}[p]
\vbox to \textheight{\suppinline
\placefloat{supp_qual_more}
\vfil
\noindent\placefloat{supp_tab_dge}\hfill\placefloat{supp_tab_geom}
\par\vfil}%
\end{figure*}
\begin{figure*}[p]
\vbox to \textheight{\suppinline
\placefloat{supp_qual_further}
\par\vfil}%
\end{figure*}
\begin{figure*}[p]
\vbox to \textheight{\suppinline
\placefloat{supp_ctrl}
\vspace{12pt}
\noindent\placefloat{supp_fig_pose}\hfill\begin{minipage}[t]{\columnwidth}\vspace{0pt}%
\placefloat{wild}\par\vspace{12pt}%
\placefloat{supp_fig_capture}%
\end{minipage}
\par\vfil}%
\end{figure*}

\section{Supplementary Video}
\label{sec:supp_video}
The video is available on the project page.
The video shows TokenBrush on unseen test people in the four styles, followed by comparisons with the baselines in the settings of the main paper, the three controls, two of the ablation examples, and results on single-image inputs and other poses.
All results in the video are rendered from the output 3DGS.
In the comparisons, every method is shown at the same views of the held-out orbit, and in the main comparison also along a free camera path.
In the main comparison of the video, most baseline results come from new runs with the same settings, so they can differ in fine detail from \mainref{fig:qual} of the main paper.

\section{Implementation Details}
\label{sec:supp_impl}

\parhead{Data engine.}
Recent image editing models such as FLUX.1 Kontext~\cite{labs2025flux} and Qwen-Image~\cite{wu2025qwen} are candidates for generating the anchors.
We use Nano Banana 2.1.
Each stylized orbit video has 80 frames, one every $4.5^\circ$, and \cref{fig:supp_data} shows paired samples of four training avatars.

\parhead{Input conversion.}
Following GaussianGPT~\cite{von2026gaussiangpt}, TokenBrush takes voxel-aligned Gaussians as input.
A 3DGS in another format is supported through a one-time conversion, which places one Gaussian in every voxel on the outer surface of the input 3DGS and fits these Gaussians to its renderings in a short optimization.
The conversion takes about \NUM{time.prep.ours}\,s on a single NVIDIA RTX 6000 Ada GPU.

\parhead{Human avatar adaptation.}
The tokenizer is fine-tuned for 45{,}000 steps on \NUM{data.adapt.avatars} avatars, which comprise the training avatars and further avatars of people outside the test set.

\parhead{Training.}
We set $\lambda_{\mathrm{perc}} = 0.04$ and $\lambda_{\mathrm{style}} = 0.3$ in stage one, and $\lambda_{\mathrm{style}} = 1$ in stage two with $\rho = 0.5$ for ink, oil and clay and $\rho = 0$ for anime.
In each stage, the learning rate decays from its base value to one tenth along a cosine schedule.
The newly added parts (the style tokens with their linear layer, the skip networks and the SH head) use ten times the learning rate of the pretrained decoder.

\parhead{Strength calibration.}
The strength percentages in the figures are on a calibrated scale: for each style, $w$ is remapped so that equal steps of the scale produce equal changes in LPIPS between the renderings at adjacent strengths.

\section{Evaluation Details}
\label{sec:supp_eval}

\parhead{Metrics.}
\cref{tab:supp_main} adds further columns to \mainref{tab:main} of the main paper.
FID and Content are the two factors of ArtFID, with Content denoting its LPIPS term.
Consistency is listed at two ranges: Long compares views seven frames apart, as in the main paper, and Short compares adjacent frames.
Both follow the evaluation code of Stylos~\cite{liu2026stylos}.
Ref-LPIPS~\cite{zhang2023ref, mei2024regs} is the LPIPS distance between the front anchor of the test subject and the renderings at the ten nearest views of the training orbit.
TokenBrush does not receive this anchor at test time, whereas the methods marked with $\dagger$ or $\ddagger$ do, so this column serves only as a reference.
An asterisk marks a significant difference to TokenBrush in either direction: the 95\% bootstrap interval of the paired difference over the test people excludes zero.
Bold marks the best value among the four methods of the main comparison.

\parhead{Baselines.}
In the main comparison, the style images of SGSST and Stylos are assigned by a fixed random permutation of the test people.
Stylos is a scene-level model and reconstructs the white background as surfaces that occlude the person from other viewpoints, so we keep only its Gaussians inside the silhouette of the input in its input views.
Stylos also predicts its own cameras, which we align to the ground-truth cameras with a similarity transform.
After this alignment, its results still differ from the input in size and position by a few percent of the body height.

\section{User Study Details}
\label{sec:supp_user}

The trials are drawn from a pool of twelve test people in the four styles, each paired with SGSST, ReGS and Stylos.
\cref{fig:supp_study_ui} shows the interface.
Each participant also answers three attention checks, in which both sides show the same video, and every participant passed at least two of them.
Each bar of \mainref{fig:user} in the main paper aggregates \NUM{study.answers.per.baseline} answers, and its 95\% interval is obtained by a bootstrap over participants.

\section{Additional Results}
\label{sec:supp_qual}

\parhead{Comparison with a 3D editing method.}
As a further reference, we run the text-driven 3D editing method DGE~\cite{chen2024dge} with its official implementation and the settings of its official style example, on the same inputs as the other baselines and with one text instruction per style, which cannot target the style set as a style image does.
TokenBrush is far ahead in style fidelity and identity on every style (\cref{tab:supp_dge}), while DGE alters the garment colors and largely loses the face (\cref{fig:supp_dge}).
DGE is slightly more consistent on average, but at a far lower style fidelity, as it flattens textures.
Its time in \cref{tab:supp_dge} includes loading its models.

\parhead{Changes of the Gaussian attributes.}
\cref{tab:supp_geom} compares, voxel by voxel, the Gaussians decoded from the same content tokens with the photorealistic token and with a style token on the test people.
All attributes change, not only the colors: the centers move by \NUM{geom.dpos.vox.lo} to \NUM{geom.dpos.vox.hi} voxels in the median, most Gaussians shrink and their longest axes turn, whereas they stay fixed in the variant without geometry stylization (row~(d) of \mainref{tab:abl} in the main paper).
Rot.\ is the angle by which the longest axis of a Gaussian turns.
It is measured only on elongated Gaussians, whose longest axis is at least twice the second longest, because a nearly round Gaussian has no well-defined axis.
The silhouettes of the two decodings overlap almost completely, and the normal maps in \cref{fig:supp_geom} show a surface restructured at the scale of strokes.

\parhead{Further results.}
We compare eight further test people in \cref{fig:supp_qual_more} and repeat \mainref{fig:qual} of the main paper with the front anchor given to SGSST and Stylos in \cref{fig:supp_qual_further}.
More control results are shown in \cref{fig:supp_ctrl}, and two test people in other poses, each given as a separate static input, in \cref{fig:supp_pose}.
Beyond the two datasets, we restyle avatars that LHM~\cite{qiu2025lhm} reconstructs from single generated images (\cref{fig:wild}) and a public in-the-wild phone capture, rescaled to the size and brightness typical of the training avatars (\cref{fig:supp_capture}).
\mbox{TokenBrush} saw neither input type in training and is applied to both without retraining.
\looseness=-1

\fi

\end{document}